\documentclass[conference]{IEEEtran}
\IEEEoverridecommandlockouts
\usepackage{cite}
\usepackage{bm}
\usepackage{amsmath,amssymb,amsfonts}
\usepackage{algorithmic}
\usepackage{graphicx}
\usepackage{textcomp}

\usepackage{booktabs}
\usepackage{multirow}
\usepackage[table]{xcolor}

\DeclareMathOperator*{\argmin}{arg\,min}
\DeclareMathOperator{\clip}{clip}

\def\BibTeX{{\rm B\kern-.05em{\sc i\kern-.025em b}\kern-.08em
    T\kern-.1667em\lower.7ex\hbox{E}\kern-.125emX}}
\begin{document}


\title{\LARGE \bf
DexTacHIL-RL: Task-Constrained Human Intervention for Visuo-Tactile Dexterous Reinforcement Learning
}


\author{Ruiqiang Wang, Fucai Zhu, Yanhou Lai, and Koichi Hashimoto
\thanks{All authors are with the Graduate School of Information Sciences,
Tohoku University, Sendai 980-8579, Japan.}%
\thanks{This work has been submitted to the IEEE for possible publication.
Copyright may be transferred without notice, after which this version may no
longer be accessible.}}

\maketitle

\begin{abstract}
Human-in-the-loop (HIL) reinforcement learning is promising for robotic manipulation, but applying it to dexterous hands remains difficult due to high-dimensional hand control and limited contact-state observability. We propose DexTacHIL-RL, a real-world visuo-tactile HIL-RL framework that represents task-relevant dexterity as progress along a task-specific path of semantic 16-DoF hand configurations. The path is constructed from a small set of key hand states collected through hand-over-hand teaching, allowing both the human operator and the policy to control dexterous motion through a shared one-dimensional progress coordinate. Fingertip tactile sensing provides direct contact information to complement vision and improve learning reliability in contact-rich tasks. Across four real-world contact-rich tasks, DexTacHIL-RL outperforms offline and interactive imitation-learning baselines. Tactile feedback increases average success from 43\% to 90\% and reduces training time by 26\% versus vision only. A controlled user study further shows higher task completion and improved usability, targeting, and fine adjustment with lower physical workload than direct dexterous teleoperation.
\end{abstract}

\section{Introduction}
Dexterous robotic hands provide independently actuated fingers and rich contact surfaces, enabling manipulation skills that are difficult for parallel grippers~\cite{overview_icra00, EyeSight_iros24}, such as in-hand manipulation~\cite{Learning_robotics20, system_corl21, Visual_sci23}, and multi-finger tool use~\cite{Dexterous_front22, tool_Front23}. Recent learning-based approaches have shown promising results in dexterous manipulation~\cite{Transferring_iros22, Sim-to-Real_arxiv}, especially when combined with teleoperation and HIL learning, which leverage human guidance to reduce exploration in high-dimensional action spaces ~\cite{MILE_arxiv}.

\begin{figure}[t]
    \centering
    \includegraphics[width=\linewidth]{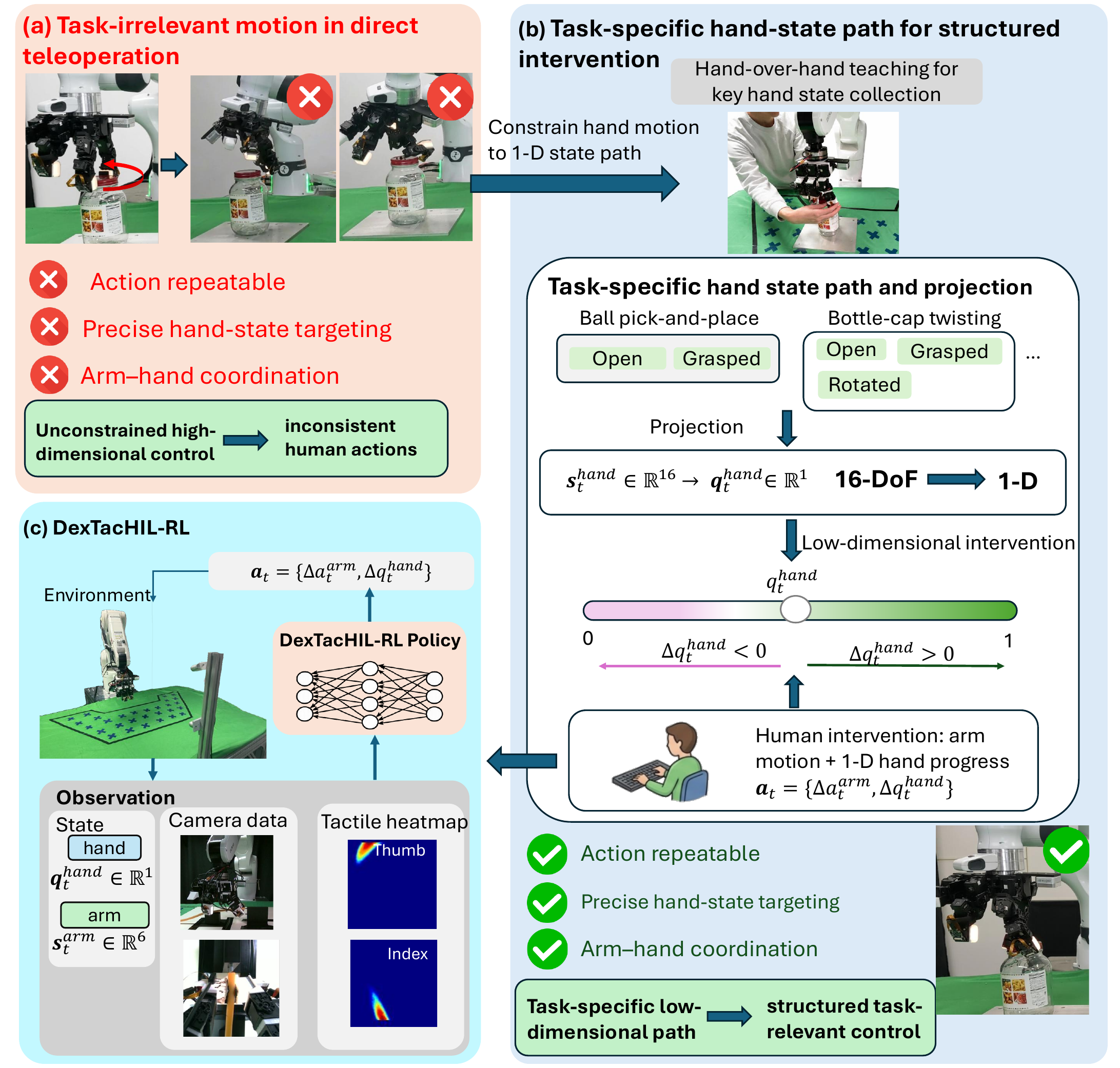}
    \caption{\textbf{Overview of DexTacHIL-RL.} \textbf{(a)} Direct dexterous teleoperation can introduce redundant or task-irrelevant motions, making human manipulation less repeatable and less consistent for intervention. \textbf{(b)} DexTacHIL-RL uses key hand states collected through hand-over-hand teaching to define a task-specific hand-state path. The raw 16-DoF hand state is projected onto this path and represented by a one-dimensional hand-progress coordinate $q_t^{\mathrm{hand}}$, enabling structured low-dimensional hand intervention. \textbf{(c)} DexTacHIL-RL integrates this interface into a visuo-tactile HIL-RL framework, where the policy observes robot state, camera images, tactile heatmaps, and hand progress, and outputs $\{\Delta a_t^{\mathrm{arm}}, \Delta q_t^{\mathrm{hand}}\}$ for real-world dexterous manipulation.}
    \label{fig:overview}
\end{figure}

Despite this progress, extending HIL learning to dexterous hands remains challenging because direct teleoperation can produce variable and task-irrelevant corrections. Effective interventions should be low-noise, task-relevant, and repeatable, whereas coupled arm-hand teleoperation may introduce redundant motion or imprecise finger control (Fig.~\ref{fig:overview}(a)). Beyond feasible human intervention, successful dexterous manipulation also requires reliable perception of local interaction. Most existing learning-based robot manipulation systems rely heavily on vision-based perception~\cite{End-to-End_Journal, Scalable_corl18}. Vision provides global scene context, but fine-grained finger-object contacts are often ambiguous due to self-occlusion and subtle interaction changes. Tactile sensing can provide direct contact information~\cite{Synesthesia_icra24, Tactile_icra20}, but its integration into HIL learning for real-world dexterous manipulation remains underexplored.

To address these challenges, we propose DexTacHIL-RL (Fig.~\ref{fig:overview}), a real-world visuo-tactile HIL-RL framework with a task-specific hand-state representation. Our core insight is that, for tasks with ordered hand-object interaction stages, dexterous intervention does not require the human operator to command arbitrary finger motions online. Instead, for such tasks, useful hand corrections correspond to moving toward a small set of task-relevant contact configurations, such as open, grasped, rotated, or aligned hand states. DexTacHIL-RL therefore uses key hand states collected through hand-over-hand teaching to define a task-relevant hand-state path, and represents the current hand state by a one-dimensional hand-progress coordinate. This formulation enables repeatable dexterous intervention through a simple low-dimensional control interface.

DexTacHIL-RL further incorporates fingertip tactile sensing using 9DTact~\cite{lin20239dtact} to improve grasp/contact observability. Across four real-world dexterous manipulation tasks, tactile feedback improves task success and training efficiency over vision alone, while a controlled user study evaluates the practicality of the proposed interface against direct dexterous teleoperation, supporting its suitability as a practical human control interface for dexterous HIL-RL.

The main contributions of this work are summarized as follows:

1) We introduce a task-constrained human intervention interface for dexterous HIL-RL. The interface represents task-relevant dexterity as progress along a hand-state path defined by semantic 16-DoF key configurations, providing a shared structured correction space for both the human operator and the policy.

2) We instantiate this interface in a real-world visuo-tactile HIL-RL system, where tactile feedback improves grasp/contact-state observability and stabilizes contact verification during learning.

3) We validate DexTacHIL-RL on four real-world dexterous manipulation tasks and further evaluate the proposed hand-state interface through a controlled user study. The proposed framework outperforms imitation-learning baselines, while tactile ablations show improved task success and training efficiency over a vision-only variant. The user study further supports the interface-level practicality of the proposed hand-state representation compared with direct dexterous teleoperation.

\section{RELATED WORK}
\textbf{Dexterous manipulation.} Dexterous manipulation has been studied through imitation learning, teleoperated demonstrations, and reinforcement learning. Imitation-based methods learn from human or teleoperated demonstrations ~\cite{li2025maniptrans, qin2021dexmv, heng2025vitacformer, LearningVisuotactile, shaw2024bimanual}, while RL-based methods often train dexterous policies in simulation with carefully designed rewards or large-scale exploration ~\cite{Visual_sci23, Bi-DexHands, dexpoint, Deepdynamicsmodels}. Although these approaches have achieved impressive manipulation skills, their high-dimensional hand action spaces are difficult to use directly as a repeatable human correction interface for dexterous HIL-RL. In contrast, our work introduces a task-specific hand-state representation that provides a structured low-dimensional correction space for the human operator and policy.

\textbf{Tactile sensing in manipulation.} Tactile sensing provides local contact information that is difficult to infer from vision alone, especially under occlusion and subtle finger-object interactions. Prior work has shown that tactile or visuo-tactile feedback can improve manipulation accuracy~\cite{field2025text2touch, Learning-BasedSlip}, contact perception, and dexterous manipulation performance ~\cite{zheng2026omnivta, gubernatorov2026hapticvla}. However, most existing studies use tactile sensing for policy learning or perception, while its role in stabilizing human-guided
dexterous HIL-RL remains less explored. We integrate fingertip tactile sensing into the proposed hand-state HIL-RL framework to improve grasp/contact verification and learning reliability in contact-rich tasks.

\textbf{Dexterous teleoperation systems.} Dexterous teleoperation systems commonly rely on wearable devices, hand motion retargeting, or vision-based hand pose estimation to map human motion to robot hand commands ~\cite{fang2025dexop, shaw2024bimanual, cheng2024opentelevision, LearningVariable}. These methods are effective for expressive motion transfer or demonstration collection, but HIL-RL requires a different interface property: online corrections should be low-noise, task-relevant, easy to provide, and repeatable. Our hand-over-hand teaching is used to collect task-relevant key hand states, from which we build a low-dimensional hand-state path for structured online correction.

\section{Method}
DexTacHIL-RL consists of three components: a task-specific hand-state representation that enables task-constrained dexterous intervention, fingertip tactile sensing for contact-state perception, and a HIL-RL policy that shares the same low-dimensional action space with human interventions. We first describe how the hand-state path is constructed from key hand states collected through hand-over-hand teaching and how it is used for projection and retargeting (\S\ref{subsec:statelib}), then present tactile observation processing (\S\ref{subsec:Tactile}) and HIL policy learning (\S\ref{subsec:human-in-the-loop}).

\begin{figure*}
    \centering
    \includegraphics[width=\linewidth]{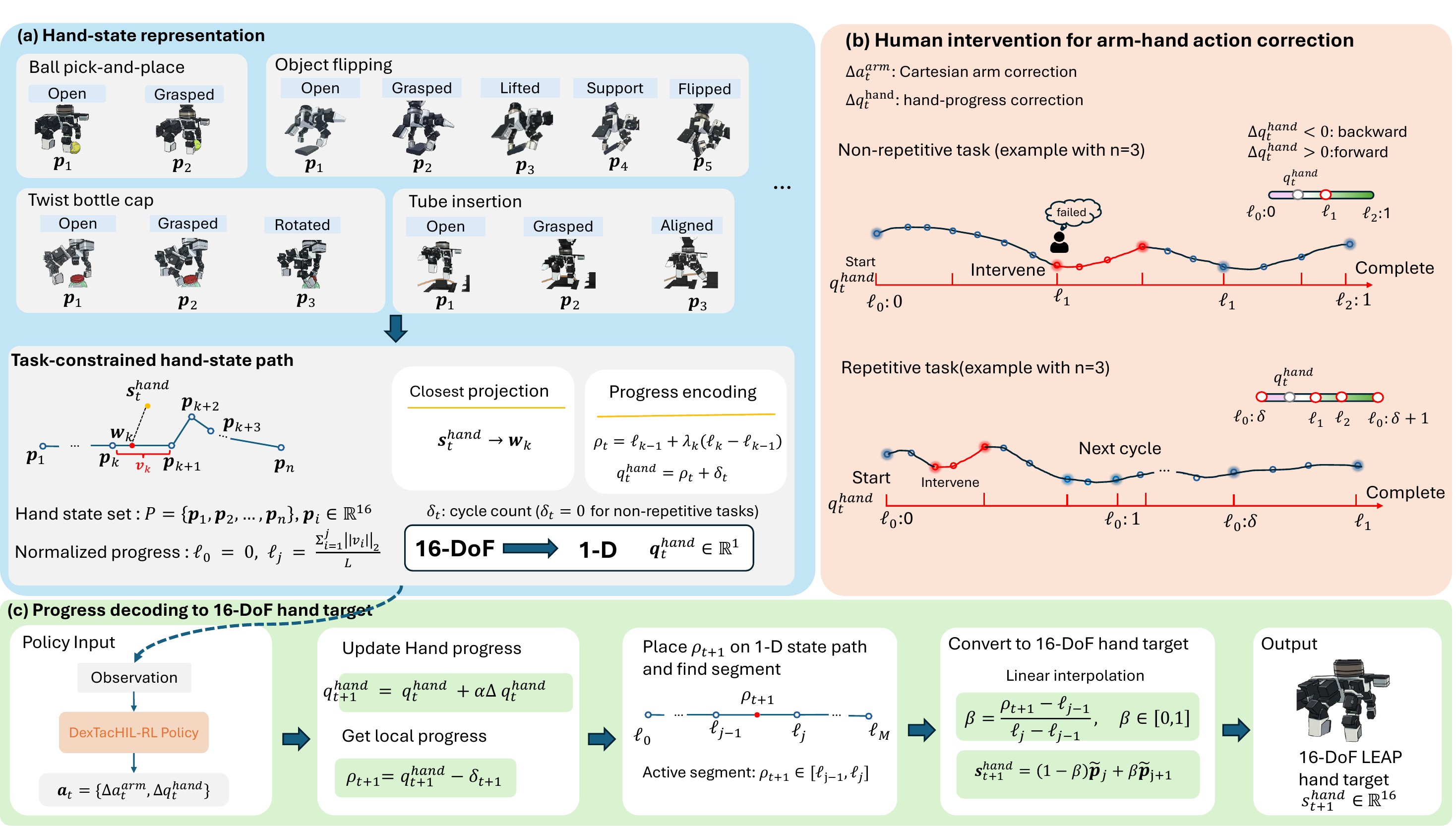}
    \caption{\textbf{Task-specific hand-state representation and low-dimensional arm-hand correction in DexTacHIL-RL.} \textbf{(a)} Key LEAP hand configurations define a task-specific piecewise-linear path in the 16-DoF hand joint space, and the current hand state is projected onto this path to obtain the one-dimensional hand-progress coordinate $q_t^{\mathrm{hand}}$. \textbf{(b)} During intervention, the operator corrects Cartesian arm translation and adjusts hand motion by moving forward or backward along the hand-state path. Open hand-state paths use a bounded progress coordinate, whereas cyclic hand-state paths allow the progress coordinate to extend across repeated cycles. \textbf{(c)} The policy or human command updates $q_t^{\mathrm{hand}}$, which is then mapped back to a 16-DoF LEAP hand target by segment localization and linear interpolation.}
    \label{fig:statelib}
\end{figure*}

\subsection{Dexterous hand-state representation}\label{subsec:statelib}
DexTacHIL-RL decomposes arm-hand control into Cartesian arm motion and task-constrained dexterous hand motion. We decompose each task into an ordered sequence according to changes in the required hand-object interaction. Key hand states are manually introduced when the next interaction requires a different hand configuration or finger-object contact role. For example, in bottle-cap twisting, the rotated state marks the end of one finger-driven twisting stage, while in object flipping, the support state marks the transition to middle-finger support before reorientation. The selected configurations are collected through hand-over-hand teaching and connected into a task-specific path. Thus, while the hand-state path is task-specific, the same construction procedure can be applied across tasks with different ordered hand-object interactions. 

We define a sequence of key hand states
$P=\{\bm{p}_1,\bm{p}_2,\ldots,\bm{p}_n\}$, where each
$\bm{p}_i\in\mathbb{R}^{16}$ denotes a 16-DoF joint configuration of the LEAP hand.

To support both open and cyclic hand-state paths, we define an ordered sequence of path anchors
$\tilde{P}=\{\tilde{\bm{p}}_1,\tilde{\bm{p}}_2,\ldots,\tilde{\bm{p}}_{M+1}\}$.
For open path, $\tilde{\bm{p}}_i=\bm{p}_i$, $M=n-1$.
For cyclic path, the path is closed by appending the initial state to the end of the sequence, $\tilde{\bm{p}}_i=\bm{p}_i$ for $i=1,\ldots,n$ and $\tilde{\bm{p}}_{M+1}=\bm{p}_1$ with $M=n$.

The hand-state path is represented as a piecewise-linear curve with segment vectors $\bm{v}_i = \tilde{\bm{p}}_{i+1}-\tilde{\bm{p}}_i,\quad i=1,\ldots,M$. Let $L=\sum_{i=1}^{M}\|\bm{v}_i\|_2$ denote the total path length. We parameterize the path by the normalized cumulative arc length

\begin{equation}
\ell_0=0,\qquad
\ell_j=\frac{\sum_{i=1}^{j}\|\bm{v}_i\|_2}{L},
\quad j=1,\ldots,M
\end{equation}
Here, $\ell_j$ represents the normalized progress value at the end of the $j$-th path segment, with $\ell_M=1$.

Let $\bm{s}_t^{\mathrm{hand}}$ denote the current 16-DoF hand joint state. Since the executed hand state may not lie exactly on the predefined path, we project it onto each path segment. For the $i$-th segment, the clipped projection coefficient is
\begin{equation}
\lambda_i =
\clip\left(
\frac{(\bm{s}_t^{\mathrm{hand}}-\tilde{\bm{p}}_i)^\top \bm{v}_i}
{\|\bm{v}_i\|_2^2},
0,1\right)
\end{equation}
The projected point on each segment is given by $\bm{w}_i = \tilde{\bm{p}}_i + \lambda_i \bm{v}_i.$
We select the closest projected point as 
\begin{equation}
k =
\argmin_{i=1,\ldots,M}
\left\|\bm{s}_t^{\mathrm{hand}}-\bm{w}_i\right\|_2 .
\label{eq:closest_projection}
\end{equation}
The normalized progress within the current traversal is then computed as
\begin{equation}
\rho_t =
\ell_{k-1}+\lambda_k(\ell_k-\ell_{k-1}),
\quad \rho_t\in[0,1].
\label{eq:rho}
\end{equation}

The hand-progress coordinate is defined as $q_t^{\mathrm{hand}}=\rho_t+\delta_t$, where $\delta_t$ is the cycle count.

For open path, $\delta_t=0$ and $q_t^{\mathrm{hand}}\in[0,1]$. For cyclic paths, $\delta_t$ is maintained by the controller as an internal cycle counter, and is incremented when $\rho_t$ wraps from the end of the path to the beginning, allowing $q_t^{\mathrm{hand}}$ to extend across multiple cycles.

During policy execution, the policy predicts an incremental command $\Delta q_t^{\mathrm{hand}}$ instead of a raw 16-DoF joint command:
\begin{equation}
q_{t+1}^{\mathrm{hand}} = q_t^{\mathrm{hand}} + \alpha\Delta q_t^{\mathrm{hand}}
\end{equation}
where $\alpha$ is a fixed scaling factor that determines the maximum progress update per control step and we set $\alpha=1/20$ in all experiments; with normalized actions clipped to $[-1,1]$, each control step changes the normalized hand progress by at most $0.05$. For open paths, $q_{t+1}^{\mathrm{hand}}$ is clipped to $[0,1]$. For a cyclic path, we use an extended nonnegative progress coordinate and allow it to increase across cycles.

To decode the updated progress back to a 16-DoF hand target, we first obtain the traversal-local progress $\rho_{t+1}=q_{t+1}^{\mathrm{hand}}-\delta_{t+1}$. We then find the active segment satisfying $\ell_{j-1} \leq \rho_{t+1} \leq \ell_{j},\quad j\in\{1,\ldots,M\}$ and compute the local interpolation ratio:
\begin{equation}
\beta =\frac{\rho_{t+1}-\ell_{j-1}}{\ell_{j}-\ell_{j-1}}, \quad \beta\in[0,1]
\end{equation}

Finally, the 16-DoF target hand joint configuration is obtained by linearly interpolating:
\begin{equation}
\bm{s}_{t+1}^{\mathrm{hand}}=(1-\beta)\tilde{\bm{p}}_j+\beta\tilde{\bm{p}}_{j+1}
\end{equation}
In implementation, the interpolated hand target is clipped to the LEAP hand joint limits and rate-limited before being sent to the controller.

\begin{figure}
    \centering
    \includegraphics[width=\linewidth]{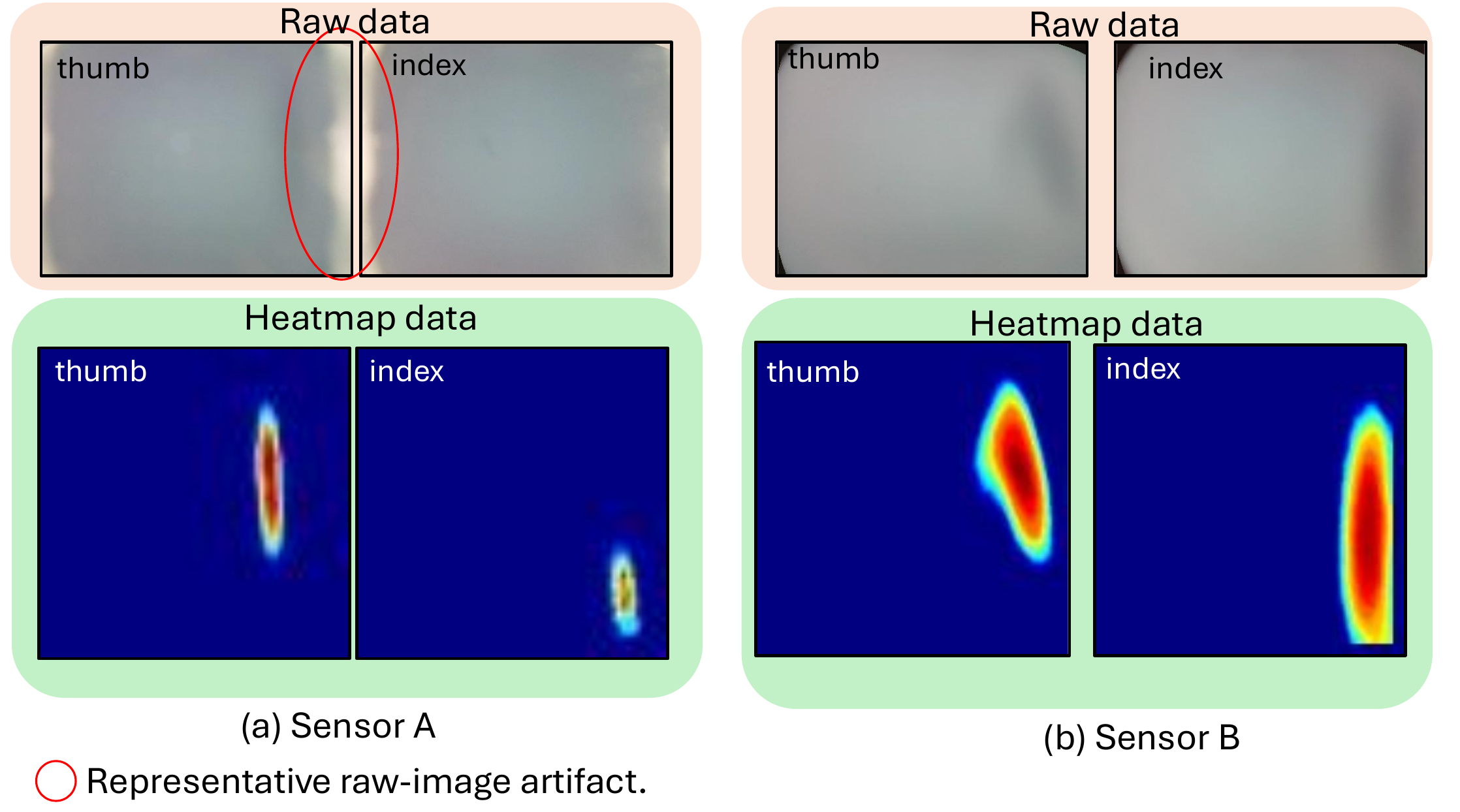}
    \caption{\textbf{Comparison of raw tactile images and heatmaps from two representative 9DTact sensor instances.} Raw tactile images show sensor-specific appearance differences, including a local artifact marked by the red ellipse. The corresponding heatmaps emphasize contact-induced deformation regions and provide a more explicit contact representation for learning. All heatmaps are visualized using the same color scale.}
    \label{fig:Comparison}
\end{figure}

\begin{figure*}
    \centering
    \includegraphics[width=\linewidth]{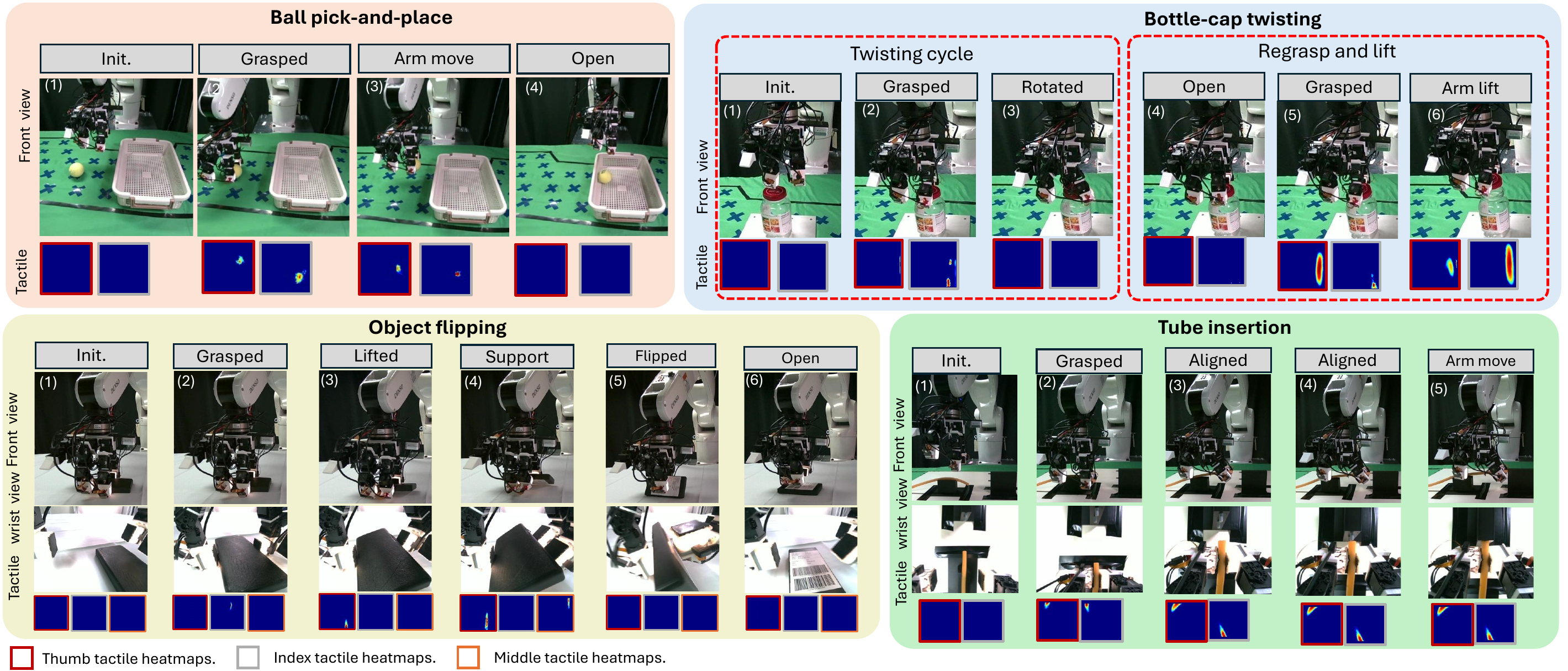}
    \caption{\textbf{Real-world dexterous manipulation tasks.} We evaluate DexTacHIL-RL on four representative contact-rich dexterous manipulation tasks: ball pick-and-place, bottle-cap twisting, object flipping and tube insertion. The figure shows representative task stages with selected camera observations and task-specific fingertip tactile heatmaps used as tactile inputs.}
    \label{fig:experiment}
\end{figure*}

\subsection{Tactile Sensing}\label{subsec:Tactile}
While the hand-state representation reduces dexterous-hand control complexity, contact-rich manipulation still requires reliable perception of local finger-object interactions. We mount 9DTact sensors on the thumb, index, and middle fingertips of the LEAP hand. For ball pick-and-place, bottle-cap twisting, and tube insertion, the policies and reward classifiers use the thumb and index tactile heatmaps as tactile inputs. For object flipping, the middle-finger tactile heatmap is additionally included because middle-finger contact provides task-relevant information during the support and flipping stages.

Rather than directly using raw tactile images as policy input, we convert them into tactile heatmaps before learning. This design is motivated by sensor-specific appearance variations in raw 9DTact images, which can arise from manual fabrication, sensor replacement, and repeated use. As shown in Fig.~\ref{fig:Comparison}, raw tactile images may contain different background appearances and local artifacts, whereas the corresponding heatmaps more clearly highlight contact-induced deformation regions. The heatmaps are obtained by reconstructing a deformation-related tactile map from the 9DTact signal, followed by normalization and colormap mapping. This process does not introduce new tactile information, but provides a more explicit and consistent contact representation for learning. 

The resulting task-specific fingertip tactile heatmaps are used as additional observation modalities and fused with camera observations and robot state for policy learning, and are also used by the reward classifier to improve grasp/contact verification.

\subsection{Human-in-the-loop Policy Learning}\label{subsec:human-in-the-loop}
We adopt HIL-SERL ~\cite{luo2024hilserl} as the base policy for its human-in-the-loop framework and strong extensibility. The observation at time step $t$ is defined as $O_t=(\bm{s}_t^{\mathrm{arm}}, q_t^{\mathrm{hand}}, I_t, T_t)$, where $\bm{s}_t^{\mathrm{arm}}$ denotes the robot arm state, $q_t^{\mathrm{hand}}$ denotes the hand-progress coordinate. $I_t$ denotes visual observation, and $T_t$ denotes  tactile heatmaps. The policy takes $O_t$ as input and predicts a low-dimensional action 
\begin{equation}
\bm{a}_t^{\mathrm{policy}}
=
\{\Delta x, \Delta y, \Delta z,
\Delta \phi, \Delta \theta, \Delta \psi,
\Delta q_t^{\mathrm{hand}}\}.
\end{equation}

The Cartesian components control the robot arm, while $\Delta q_t^{\mathrm{hand}}$ advances or reverses the dexterous hand along the task-specific hand-state path. Thus, DexTacHIL-RL learns a coordinated arm-hand policy: the arm controls end-effector motion in Cartesian space, while the hand progresses along the task-specific state path through $\Delta q_t^{\mathrm{hand}}$, rather than raw 16-DoF joint commands. 

After constructing the hand-state path, we collect initial demonstrations and online interventions using the same keyboard interface. In our experiments, the keyboard provides six Cartesian translation commands $(\pm x, \pm y, \pm z)$ and two hand-progress commands (forward/backward); rotational corrections are set to zero, while the rotational channels are retained for compatibility with 6-DoF input interfaces. At each time step, the transition stores the observation $O_t$, the executed action $\bm{a}_t$, and an intervention flag $\sigma_t\in\{0,1\}$. 

During online learning, the policy action is executed when no intervention is needed; otherwise, the operator applies a keyboard correction to the policy action and the corrected transition is marked with $\sigma_t=1$. After each episode, all transitions are stored in the replay buffer, while intervened transitions are additionally stored in the demonstration buffer. During training, we sample an equal number of transitions from the replay buffer and the demonstration buffer, following HIL-SERL.

\section{Experiment}
In this section, we aim to address the following research questions: (Q1) Can DexTacHIL-RL handle representative contact-rich dexterous manipulation tasks? (Q2) Can DexTacHIL-RL improve manipulation performance compared with imitation learning baselines under real-world dexterous manipulation? (Q3) Under the proposed hand-state interface, does tactile sensing improve grasp/contact-state observability, task success, and training efficiency? (Q4) Is the proposed hand-state interface a practical human control interface for dexterous HIL-RL?

\begin{table*}[t]
\centering
\setlength{\tabcolsep}{12pt}
\renewcommand{\arraystretch}{1.15}
\caption{Quantitative results on four real-world dexterous manipulation tasks.}
\label{table:experiment_result}

\resizebox{\textwidth}{!}{
\begin{tabular}{lccccccccc}
\toprule
\multirow{2}{*}{\textbf{Task}}
& \multicolumn{3}{c}{\textbf{Training time(h)}}
& \multicolumn{3}{c}{\textbf{Success rate}}
& \multicolumn{3}{c}{\textbf{Completion time(s)}} \\
\cmidrule(lr){2-4} \cmidrule(lr){5-7} \cmidrule(lr){8-10}
& w/o Tactile & w/ Tactile & $\Delta$
& w/o Tactile & w/ Tactile & \textbf{$\Delta$ (pp)}
& w/o Tactile & w/ Tactile & $\Delta$\\
\midrule

Ball pick-and-place
& 4 & 2.6 & \textbf{-35\%}
& 15\% & 85\% & \textbf{70\%}
& 16 & 24 & 50\%\\

Bottle-cap twisting
& 5.1 & 4 & \textbf{-22\%}
& 80\% & 85\% & \textbf{5\%}
& 25 & 22 & \textbf{-12\%} \\

Object Flipping
& 1.7 & 1.5 & \textbf{-12\%}
& 40\% & 90\% & \textbf{50\%}
& 12 & 10 & \textbf{-17\%} \\

Tube insertion
& 4.4 & 3.3 & \textbf{-25\%}
& 35\% & 100\% & \textbf{65\%}
& 28 & 19 & \textbf{-32\%} \\

\midrule
\textbf{Average}
& 3.8 & 2.8 & \textbf{-26\%}
& 43\% & 90\% & \textbf{47\%}
& 20 & 18 & \textbf{-10\%} \\

\bottomrule
\end{tabular}}
\end{table*}

\begin{table*}[t]
\centering
\setlength{\tabcolsep}{6pt}
\renewcommand{\arraystretch}{1.15}
\caption{Comparison of various methods on four tasks.}
\label{table:baseline_comparison}

\resizebox{\textwidth}{!}{
\begin{tabular}{lcccccc}
\toprule
\multirow{2}{*}{\textbf{Task}}
& \multicolumn{3}{c}{\textbf{Success rate}}
& \multicolumn{3}{c}{\textbf{Completion time (s)}} \\
\cmidrule(lr){2-4}
\cmidrule(lr){5-7}

& HG-DAgger & DP & DexTacHIL-RL (Ours)
& HG-DAgger & DP & DexTacHIL-RL (Ours) \\
\midrule

Ball pick-and-place
& 20\% & 60\% & \textbf{85\%}
& 36 & 33 & \textbf{24} \\

Bottle-cap twisting
& 5\% & 30\% & \textbf{85\%}
& 36 & 47 & \textbf{22} \\

Object flipping
& 65\% & 70\% & \textbf{90\%}
& 11 & 17 & \textbf{10} \\

Tube insertion
& 0\% & 20\% & \textbf{100\%}
& - & 30 & \textbf{19} \\

\midrule

Average
& 23\% & 45\% & \textbf{90\%}
& 28 & 32 & \textbf{18} \\

\bottomrule
\end{tabular}
}
\end{table*}

\subsection{Setup}\label{Setup}
\textbf{Platform}. The experimental platform~\cite{ImpedanceControl} consists of a Denso robot arm and a LEAP dexterous hand, an ATI force/torque sensor for hand-over-hand teaching via impedance control ~\cite{ROBIO_FT}, three fingertip 9DTact sensors~\cite{lin20239dtact}, and front-view RealSense D455 and wrist-mounted D405 cameras.

\textbf{Tasks}. We evaluate four real-world dexterous contact-rich tasks: ball pick-and-place, bottle-cap twisting, object flipping and tube insertion, as shown in Fig.~\ref{fig:experiment}. These tasks cover grasp verification under occlusion, cyclic hand-state transitions, coordinated multi-finger reorientation, and precise insertion; object flipping specifically requires maintaining a thumb-index grasp while introducing middle-finger support during reorientation.

\textbf{Implementation}. Following HIL-SERL, we train a binary reward classifier for each task, where each frame is labeled as positive or negative. The vision-only setting uses task-specific camera observations; while the visuo-tactile setting additionally uses task-specific fingertip tactile heatmaps. The ball pick-and-place task uses one front camera, the bottle-cap twisting, object flipping and the tube insertion tasks use one front-view camera and one wrist-mounted camera.

For ball pick-and-place and bottle-cap twisting, which were difficult to train end-to-end, we use two sequentially executed subpolicies and report their summed training time. Thus, these experiments evaluate multi-stage manipulation rather than end-to-end long-horizon learning.

\textbf{Baselines}. We compare DexTacHIL-RL with two imitation-learning baselines, HG-DAgger~\cite{hg-dagger} and Diffusion Policy (DP)~\cite{diffusion-policy}. Both baselines use the same observation modalities and task-constrained action representation as DexTacHIL-RL. For HG-DAgger, we first pretrain a base policy with behavioral cloning using 50 offline human demonstrations. We then run this policy and collect human expert corrections, matching the numbers of rollout trials and human interventions used during DexTacHIL-RL training. DP is trained offline using the same 50 demonstration trajectories as HG-DAgger for 1000 epochs, without additional online interaction.

\textbf{Protocols}. For DexTacHIL-RL, we collect 20 demonstration trajectories per task using the low-dimensional keyboard interface. All experiments are conducted on a workstation with an NVIDIA RTX 5090 GPU. Each policy is evaluated over 20 trials per task including HG-DAgger and DP baseline. Training time is reported as the elapsed wall-clock time from the start of training to the checkpoint selected for final evaluation.

\subsection{Results and Ablations}
\textbf{DexTacHIL-RL handles representative contact-rich dexterous manipulation tasks (Q1).} In the full visuo-tactile setting, DexTacHIL-RL achieves success rates of 85\%, 85\%, 90\% and 100\% on ball pick-and-place, bottle-cap twisting, object flipping and tube insertion, respectively, with an average success rate of 90\% (Table~\ref{table:experiment_result}). Notably, Object flipping reaches 90\% success after 1.5h of training, supporting the applicability of the proposed representation to multi-finger dexterous manipulation.

\textbf{DexTacHIL-RL outperforms imitation learning baselines (Q2).} As shown in Table~\ref{table:baseline_comparison}, DexTacHIL-RL achieves an average success rate of 90\%, compared with 23\% for HG-DAgger and 45\% for DP. For DP, small-magnitude actions were mainly observed around the reset pose and during fine manipulation, possibly because pauses between keyboard inputs introduce zero-action frames into the demonstrations and bias the policy toward near-zero actions. HG-DAgger exhibited a different failure mode, with unsuccessful trials often oscillating around the grasping region without establishing a stable grasp. These results indicate that, under the proposed representation, DexTacHIL-RL provides a substantial advantage over both offline and interactive imitation learning in these real-world tasks.

\begin{figure}
    \centering
    \includegraphics[width=\linewidth]{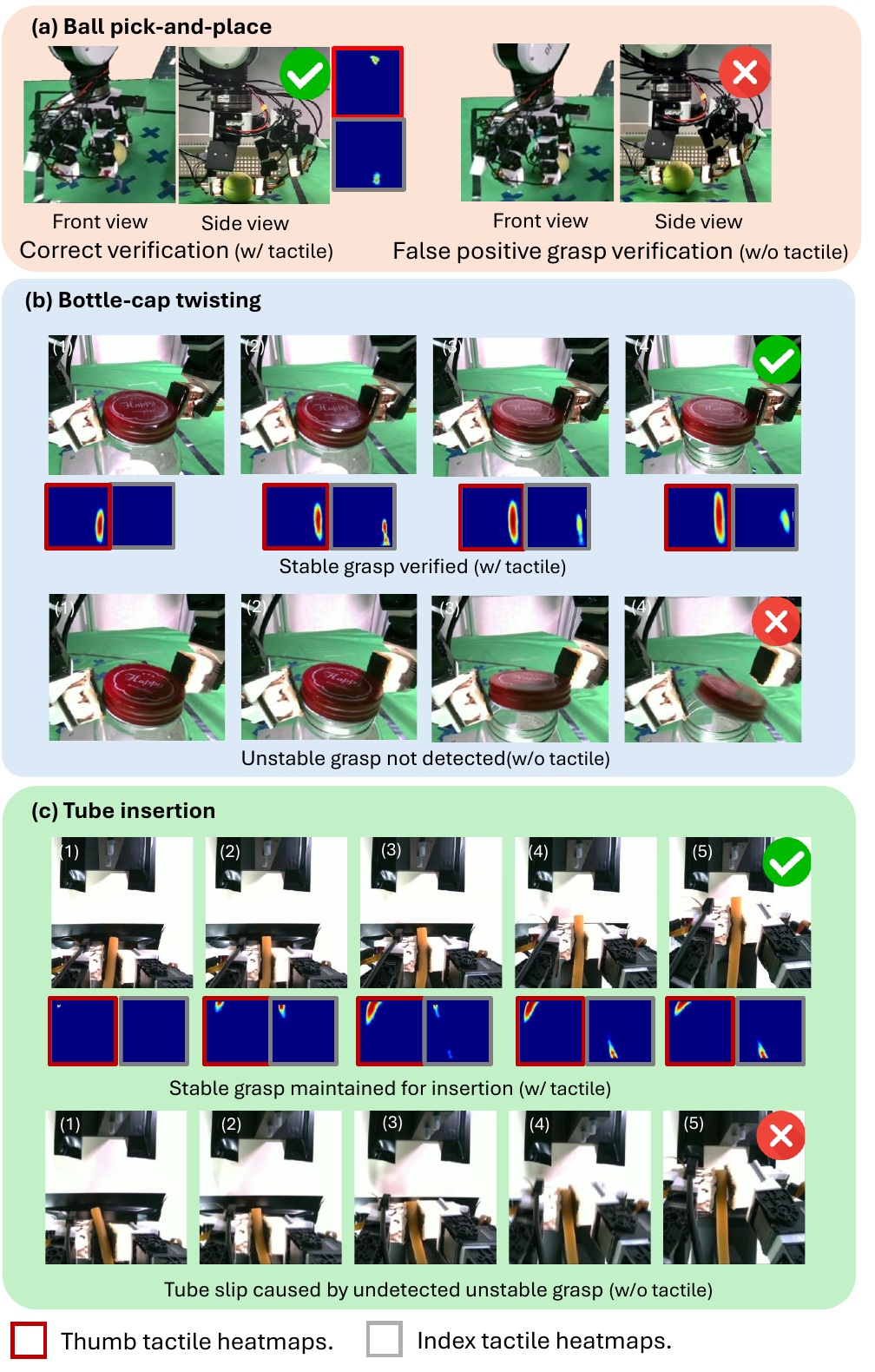}
    \caption{\textbf{Effect of tactile sensing on grasp/contact verification in representative manipulation tasks.} Green check marks indicate successful cases with tactile sensing, and red crosses indicate failure cases without tactile sensing. \textbf{(a)} In ball pick-and-place, the visual-only classifier uses only the front-view image, where grasp success is ambiguous under occlusion; the side-view image is shown only for visualization. \textbf{(b)} In bottle-cap twisting, vision alone cannot reliably distinguish stable grasp from incidental contact during lifting. \textbf{(c)} In tube insertion, undetected unstable grasp may cause tube slip during insertion.}
    \label{fig:Tactile}
\end{figure}

\textbf{A major benefit of tactile sensing is improved grasp/contact observability, which contributes to higher task success and training efficiency (Q3).} As shown in Table~\ref{table:experiment_result}, adding tactile feedback under the proposed hand-state interface increases the average success rate from 43\% to 90\% and reduces the average training time by 26\% compared with the vision-only variant. This effect is most evident in ball pick-and-place. As shown in Fig.~\ref{fig:Tactile}(a), the visual-only reward classifier uses only the front-view image, where grasp success is ambiguous under hand-object occlusion. Without tactile feedback, the classifier may falsely verify an unsuccessful grasp, causing the policy to proceed to the placing stage without a stable grasp. Tactile feedback increases the full-task success rate from 15\% to 85\%. The longer completion time with tactile feedback in ball pick-and-place task (16s to 24s) is due to the success-only timing metric: the vision-only policy succeeds only in a few easier, faster trials, whereas tactile feedback enables more reliable full-task executions.

Similar effects are observed in bottle-cap twisting and tube insertion. Tactile feedback helps distinguish stable grasp from incidental contact during cap lifting (Fig.~\ref{fig:Tactile}(b)), while in tube insertion it helps detect unstable grasp states that may otherwise lead to tube slip (Fig.~\ref{fig:Tactile}(c)).

Object flipping also benefits from tactile feedback, with the success rate increasing from 40\% to 90\%. Without tactile feedback, an unstable grasp may go unverified, and subsequent arm motion can result in a higher grasp near the object's upper edge, reducing the lift range available for middle-finger support. Tactile feedback helps establish a more suitable initial grasp for support and flipping.

\subsection{User Study}\label{User_Study}
To evaluate the proposed hand-state representation as a human control interface, we compare it with ViHaTeleop~\cite{ViHaTeleop}, which tracks the operator's wrist and finger motions using a VSLAM/IMU tracker and a wrist-mounted hand-facing camera, and retargets them to control a Franka arm with a LEAP Hand. In contrast to our task-constrained hand-state interface, ViHaTeleop provides direct high-dimensional arm-hand teleoperation. For compatibility with the ViHaTeleop baseline, the study was performed on a Franka + LEAP Hand platform. Eight participants performed ball pick-and-place, bottle-cap twisting, and tube insertion using both interfaces after a 3-min familiarization period, followed by five evaluation trials per task. The study evaluates teleoperation rather than online RL intervention to isolate interface-level task completion, usability, targeting, fine adjustment, and physical workload.

\textbf{The hand-state interface supports practical human control for dexterous HIL-RL (Q4)}. As shown in Table~\ref{table:success_rate_user_study}, the proposed interface achieved high task success rates across all three tasks, with an average success rate of 91\%, compared with ViHaTeleop, which achieved an average success rate of 60\%. The proposed interface showed larger gains in bottle-cap twisting and tube insertion, where precise task-relevant hand configurations are more critical. These results suggest that constraining dexterous hand motion to task-relevant state transitions helps users complete contact-rich manipulation tasks reliably.

This reliability is particularly important for dexterous HIL-RL, where the operator is not expected to teleoperate the full trajectory, but to provide timely and stable corrections when the policy produces incorrect hand motions or unstable grasp states. The higher success rates suggest that the proposed representation reduces the chance of producing task-irrelevant or unstable finger configurations, especially in tasks requiring precise hand-object interaction.

\begin{figure}
    \centering
    \includegraphics[width=\linewidth]{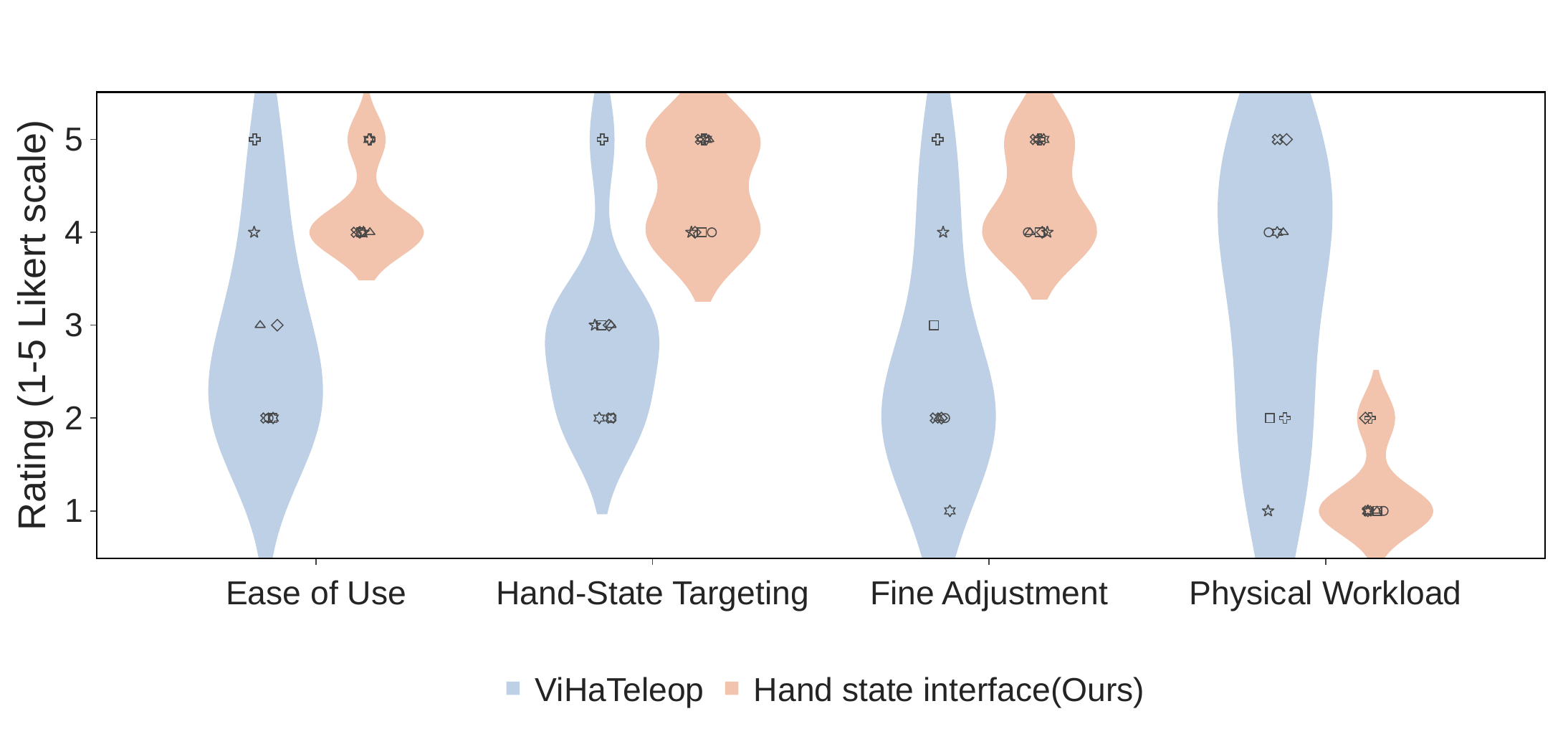}
    \caption{\textbf{User study results comparing ViHaTeleop and the proposed hand-state interface.} Violin plots show subjective ratings on a 1--5 Likert scale for ease of use, hand-state targeting, fine adjustment, and physical workload. Compared with ViHaTeleop, the proposed interface achieves higher ratings in ease of use, hand-state targeting, and fine adjustment, while reducing physical workload (lower is better). Blue denotes ViHaTeleop and orange denotes our method.
}
    \label{fig:user_study}
\end{figure}

The subjective ratings in Fig.~\ref{fig:user_study} further support this observation. Participants rated our interface significantly higher in ease of use ($2.88\pm1.13$ to $4.25\pm0.46$, $p=0.031$), hand-state targeting ($2.88\pm0.99$ to $4.50\pm0.53$, $p=0.016$), and fine adjustment capability ($2.63\pm1.30$ to $4.38\pm0.52$, $p=0.031$). The physical workload score also decreased from $3.38\pm1.51$ to $1.25\pm0.46$ ($p=0.031$), where lower is better. Together, the objective success rates and subjective ratings support the interface-level practicality of the proposed hand-state representation as a usable, precise, and low-burden human control interface for dexterous HIL-RL.

\begin{table}[t]
\centering
\setlength{\tabcolsep}{6pt}
\renewcommand{\arraystretch}{1.15}
\caption{Task success rates in the user study.}
\label{table:success_rate_user_study}

\resizebox{\columnwidth}{!}{
\begin{tabular}{lccc}
\toprule
\textbf{Task} & \textbf{ViHaTeleop} & \textbf{Hand state interface(ours)} & \textbf{$\Delta$}\textbf{(pp)}\\
\midrule

Ball pick-and-place & 88\% & 100\% & 12\% \\
Bottle-cap twisting & 53\% & 85\% & 32\% \\
Tube insertion & 40\% & 88\% & 48\% \\

\midrule
\textbf{Average} & 60\% & 91\% & 31\% \\

\bottomrule
\end{tabular}
}
\end{table}

\section{Conclusion}
We presented DexTacHIL-RL, a real-world visuo-tactile HIL-RL framework for dexterous manipulation. The core component is a task-constrained human intervention interface based on a task-specific hand-state representation. It maps raw 16-DoF hand control to a one-dimensional progress command along semantic key hand states, providing a shared structured action and correction space for the policy and the human operator. Within this interface, fingertip tactile sensing improves contact-state observability and grasp/contact verification, increasing the average task success rate from 43\% to 90\% and reducing training time by 26\% compared with a vision-only variant. A controlled user study further supports the interface-level practicality of the proposed hand-state representation, showing improved task completion, hand-state targeting, fine adjustment, and reduced physical workload compared with direct dexterous teleoperation.

Several limitations remain. The hand-state path is defined separately for each task and supports forward/backward correction along an ordered state sequence, but not arbitrary off-path recovery or branching contact sequences. Tactile feedback is currently used mainly for grasp/contact verification, and some long-horizon tasks still rely on sequential subpolicies. Future work will focus on more robust tactile sensing and end-to-end long-horizon learning.

\vspace{12pt}

\end{document}